%% file: main.tex
\documentclass[letterpaper, 10 pt, conference]{ieeeconf}  % Comment this line out if you need a4paper

\IEEEoverridecommandlockouts                              % This command is only needed if 
\usepackage{graphics} % for pdf, bitmapped graphics files
\usepackage{mathptmx} % assumes new font selection scheme installed
\usepackage{times} % assumes new font selection scheme installed
\usepackage{amsmath} % assumes amsmath package installed
\usepackage{amssymb}  % assumes amsmath package installed
\usepackage{graphicx}
\usepackage{subcaption}
\usepackage{booktabs}
\usepackage[style=ieee, backend=biber, url=false, doi=false, isbn=false, eprint=false]{biblatex}
\usepackage{array}
\usepackage{multirow}
\usepackage{ifthen}
\usepackage{arydshln}
\usepackage[T1]{fontenc}
\usepackage[utf8]{inputenc}

\newboolean{showRelativeError}
\newboolean{showTranslationalError}
\newboolean{showRotationalError}
\newboolean{showTiming} 
\title{\LARGE \bf
MonoS6VO: Efficient Mamba-Based Monocular Visual Odometry for Forest Environments
}
\author{\authorblockN{Lucas B. V. de Cordova\authorrefmark{2}, Christopher A. A. Tatsch, Luís F. M. Quadros\authorrefmark{2}, Matheus G. Mateus\authorrefmark{2}, \\ Rodrigo S. Guerra\authorrefmark{2}, Paulo L. J. Drews-Jr.\authorrefmark{2}}
\authorblockA{\authorrefmark{2} \textit{Centro de Ciências Computacionais (C3), Universidade Federal do Rio Grande, Rio Grande, Brasil}}
\authorblockA{E-mails: \{lucasbenedetti.ppgmc, paulodrews, rodrigo.guerra\}@furg.br} \authorblockA{E-mail: christophertatsch@ieee.org}}

\begin{document}
\maketitle
\thispagestyle{empty}
\pagestyle{empty}

%%%%%%%%%%%%%%%%%%%%%%%%%%%%%%%%%%%%%%%%%%%%%%%%%%%%%%%%%%%%%%%%%%%%%%%%%%%%%%%%
\begin{abstract}
UAVs flying under forest canopy cannot rely on GNSS and must estimate their
motion from onboard sensors. Cameras suit small platforms in weight, power,
and cost, but forests challenge visual odometry (VO) with repetitive textures
and abrupt illumination changes. \textit{State of the Art} learned feature matchers handle such ambiguity well, yet their attention layers scale quadratically with the number
of keypoints, and most learned monocular VO methods recover translation only
up to scale, requiring additional sensors or external alignment. We propose
MonoS6VO, a monocular VO pipeline built on two components. SelectiveGlue, our
main contribution, replaces intra-image self-attention entirely with a state-space model based on Mamba-3 concepts, making intra-image context aggregation linear in
the number of keypoints while retaining cross-attention between images. The
Fourier Pose Decoder treats correspondences as an unordered set, down-weights
outliers through attention pooling, and decouples translation into direction
and magnitude to regress metric motion directly. On TartanAir forest scenes, MonoS6VO reduces absolute trajectory error from 11.86~m to 7.32~m on average relative to ForestVO, with higher matching accuracy, and runs at 1.38$\times$ the frame rate with 36\% less memory.
We also present a dataset of real-world UAV forest flights. Evaluation shows MonoS6VO as a promising approach for forest environments, consistently outperforming the state of the art across all metrics and achieving lower trajectory errors than a commercial VO solution.
\end{abstract}

%%%%%%%%%%%%%%%%%%%%%%%%%%%%%%%%%%%%%%%%%%%%%%%%%%%%%%%%%%%%%%%%%%%%%%%%%%%%%%%%

\input{sections/01_intro}
\input{sections/02_related}
\input{sections/03_methods}
\input{sections/04_experiments}
\input{sections/05_conclusion}    


%%%%%%%%%%%%%%%%%%%%%%%%%%%%%%%%%%%%%%%%%%%%%%%%%%%%%%%%%%%%%%%%%%%%%%%%%%%%%%%%

%%%%%%%%%%%%%%%%%%%%%%%%%%%%%%%%%%%%%%%%%%%%%%%%%%%%%%%%%%%%%%%%%%%%%%%%%%%%%%%%

%\section*{ACKNOWLEDGMENT}
% Funding

% Use of AI

% Datasets that we used 

%%%%%%%%%%%%%%%%%%%%%%%%%%%%%%%%%%%%%%%%%%%%%%%%%%%%%%%%%%%%%%%%%%%%%%%%%%%%%%%%

\printbibliography{}

\end{document}

%% file: sections/01_intro.tex
\section{Introduction}
\label{section:intro}

Below-canopy flight lets UAVs measure stems, inspect the understory, and
search for missing persons where observation from above
fails~\cite{torresan2017forestry, tian2020sar}, but its localization cannot rely on GNSS signal, which foliage attenuates and trunks corrupt with
multipath~\cite{kaartinen2015gnss}. On small platforms, where the weight and
power of LiDAR are hard to accommodate, state estimation then rests largely on
cameras. Adding an IMU reduces drift and makes metric scale
observable~\cite{qin2018vinsmono}, yet a visual-inertial estimator still
relies on its visual front end outside brief inertial-only intervals, so the
visual estimate largely determines the accuracy of the whole system. We
therefore focus on monocular VO itself, which can run alone or serve as the
front end of a visual-inertial pipeline.

\begin{figure}[!t]
    \centering
    \begin{subfigure}[b]{1\linewidth}
        \centering
        \includegraphics[width=\linewidth]{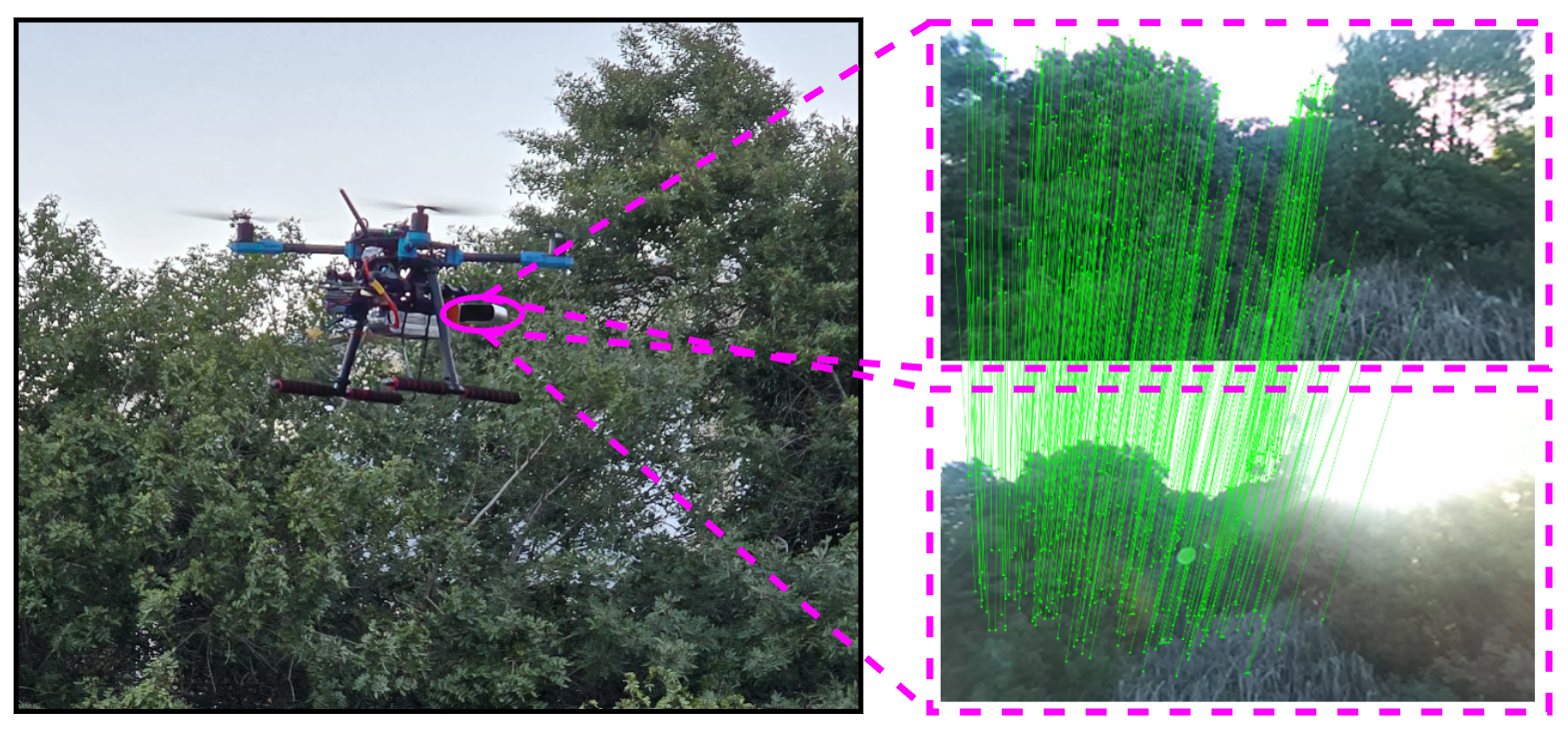}
        \caption{}
        \label{fig:teaser_a}
    \end{subfigure}
    
    \vspace{0.4cm} %needs jump lines
    
    \caption{(\ref{fig:teaser_a}) shows our UAV during a forest flight (left) and consecutive onboard frames with SelectiveGlue correspondences (right), showing consistent matches across repetitive texture and a sharp transition from shade to direct sunlight.}
    \label{fig:teaser}
\end{figure}

Classical VO pipelines detect features in consecutive frames, match them, reject outliers with RANSAC, and recover the relative motion by decomposing the essential matrix~\cite{nister2004visual}; since monocular geometry constrains translation only up to scale, metric motion must come from additional sensors or from learned priors. This pipeline works
well in structured environments, but forests break its assumptions: tree trunks and foliage produce highly repetitive, visually similar textures that yield ambiguous matches; wind moves leaves and
branches, violating the static-scene assumption; and the canopy creates abrupt transitions between sunlit and shaded regions. Figure~\ref{fig:teaser} shows our UAV during flight tests in these conditions. Learned matchers such as SuperGlue~\cite{superglue2020cvpr} and LightGlue~\cite{lightglue2023ICCV} are considerably more robust to such ambiguity, but their attention layers scale quadratically with the number of keypoints, a significant cost on UAV hardware where matching must run in real time alongside the rest of the autonomy stack.

The pose stage has its own limitation: monocular geometry constrains
translation only up to scale, so metric motion must come from additional
sensors or from learned priors. ForestVO~\cite{pritchard2025forestvo}
regresses metric pose directly from matched keypoints, but that imposes a
sequential order on the unordered correspondences, averages them so that
outliers weigh as much as inliers, and regresses translation as a single
vector that entangles direction with scale.

We propose MonoS6VO, a monocular VO pipeline for UAV flight in forests that addresses both stages. Our contributions are:
\begin{itemize}
    \item \textit{SelectiveGlue}, a hybrid matcher whose intra-image context aggregation is fully linear in the number of keypoints: a selective state-space model inspired by Mamba-3~\cite{mamba32026ICLR} concepts, replaces self-attention entirely, rather than being concatenated with it as in prior Mamba-based matchers~\cite{mambaglue2025ICRA}, while cross-attention between images is retained;

    \item The \textit{Fourier Pose Decoder}, a Transformer that treats correspondences as an unordered set: it encodes keypoint coordinates with Learnable Fourier features, down-weights outliers through attention pooling, and decouples translation into direction and magnitude;
    
    \item A real-world dataset of UAV forest flights, used to evaluate accumulated trajectory error under real flight conditions.
\end{itemize}

The remainder of this paper is organized as follows.
Section~\ref{section:related_work} reviews related work on visual odometry and learned feature matching. Section~\ref{section:methodology} describes SelectiveGlue and the Fourier Pose Decoder. Section~\ref{section:experiments} evaluates the approach on benchmark datasets and real-world forest flights, comparing it with state-of-the-art methods. Finally,
Section~\ref{section:conclusion} concludes the paper and outlines directions for future work.

The source code, pretrained weights, and the real-world forest flight dataset will be made publicly available upon acceptance.

%% file: sections/02_related.tex
\section{Related Work}
\label{section:related_work}

Monocular VO typically divides the problem in two stages: establishing
correspondences between consecutive frames and estimating the relative camera
motion from them. We review how each stage has evolved from classical to
learning-based approaches, then discuss VO in forest environments.

\subsection{Feature Matching}
Feature-based systems such as ORB-SLAM~\cite{orbslam2015ieeeTR} detect handcrafted features and match them by nearest-neighbor search with a ratio test, but their patch-based descriptors are ambiguous in low-texture or repetitive regions, causing tracking failure. Direct methods such as DSO~\cite{dso2018tpami} avoid explicit matching by minimizing photometric error, but rely on brightness constancy, which abrupt illumination changes under canopy readily violate.

Learning-based methods first replaced the handcrafted components. SuperPoint~\cite{superpoint2018CVPR} jointly learns a keypoint detector and descriptor through self-supervision, producing features more robust to
viewpoint and illumination changes, but matching still relied on nearest-neighbor search,
which compares each descriptor in isolation. SuperGlue~\cite{superglue2020cvpr} addressed this by learning the matching itself: alternating self- and cross-attention
refines each descriptor with the context of both images, and optimal transport
predicts the assignment, substantially improving robustness to large viewpoint
changes and repetitive structure. LightGlue~\cite{lightglue2023ICCV} accelerates this by adapting network depth and pruning unmatchable points per image pair, while detector-free methods such as LoFTR~\cite{loftr2021cvpr} match densely using linear attention approximations.

Despite these gains, attention-based sparse matchers remain quadratic in the number of keypoints in time and memory. This is most limiting exactly where robustness matters: repetitive or ambiguous textures require more keypoints to
retain enough correct matches, so cost grows with scene difficulty. Mamba~\cite{mamba2024COLM}, a selective state space model, offers an alternative with linear complexity in sequence length, and recent matchers adopt it with
accuracy competitive with attention-based approaches~\cite{jamma2025CVPR,mambaglue2025ICRA}. MambaGlue concatenates self-attention and MambaVision~\cite{mambavision2025cvpr} representations, retaining a quadratic intra-image stage, whereas we replace it entirely and inject keypoint geometry directly into the state-space input. To our knowledge, however, Mamba-based matchers have not yet been integrated into a VO pipeline or evaluated in forest environments.

\subsection{Pose Estimation}

Given 2D--2D correspondences, classical VO estimates the essential matrix with
minimal solvers such as the five-point algorithm~\cite{nister2004visual} inside
RANSAC and decomposes it into a rotation and a translation known only up to
scale. These solvers are accurate given sufficient inliers, but the number of
RANSAC iterations grows rapidly with the outlier ratio, and metric scale must
come from additional sensors.

Learning-based approaches replace part or all of this geometric stage. DeepVO~\cite{wang2017deepvo} regresses pose end-to-end from raw image sequences with a recurrent network, but must learn geometry implicitly from appearance. DeepV2D~\cite{DeepV2D2020ICLR} instead embeds geometry in a differentiable
pipeline that alternates depth prediction and motion estimation. TartanVO~\cite{wang2021tartanvo} mirrors the two-stage structure of classical VO, estimating dense optical flow and regressing the relative pose from it,
and generalizes across datasets without fine-tuning. Both DeepV2D and TartanVO, however, recover translation only up to scale and require external alignment to produce metric trajectories.

\subsection{Visual Odometry in Forests}
Forests challenge both stages with repetitive bark and foliage textures, wind-driven motion, and abrupt illumination changes under the canopy. Existing UAV systems for forest flight largely rely on visual-inertial or LiDAR-based estimation~\cite{liu2022largescale, chen2020sloam}. ForestVO~\cite{pritchard2025forestvo}, to our knowledge the first learning-based VO designed for forests, evaluates learned extractors and matchers on forest imagery and replaces TartanVO’s pose network with a Transformer that regresses metric 6-DoF pose from matched keypoints, trained on TartanAir~\cite{tartanair2020iros} forest scenes. Its design, however, has three limitations: the matcher retains the quadratic cost of attention, limiting onboard keypoint count; the pose Transformer imposes an arbitrary sequential order on the unordered correspondences and aggregates them by averaging, letting outliers weigh as much as inliers; and it regresses translation as a single vector, entangling direction with the unobservable scale. We address each of these limitations.

%% file: sections/03_methods.tex
\begin{figure*}[!thb]
    \centering
    \includegraphics[width=\linewidth]{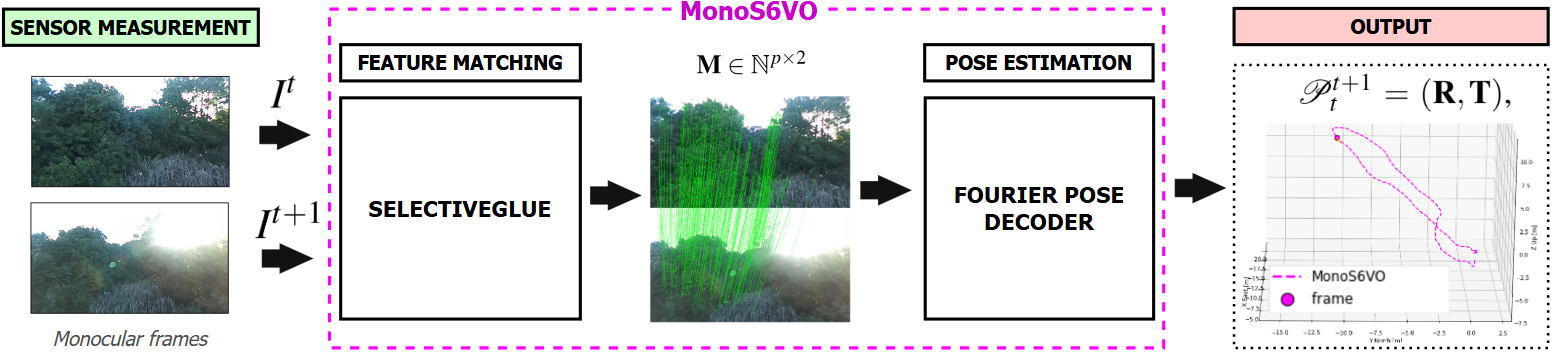}%
    \caption{First, the \textit{Feature Matching} module takes the image pair and performs sparse feature extraction and matching. The module's output consists of a subset of predicted matches in the form of a relational matrix $\mathbf{M} \in \mathbb{N}^{p \times 2}$, where $p$ is the total number of matches found; each row stores an index pair $(i, j)$ referencing a keypoint $\mathbf{p}^{t}_i$ and its predicted corresponding point $\mathbf{p}^{t+1}_j$, respectively. Subsequently, the subset $\mathbf{M}$ feeds into the \textit{Fourier Pose Decoder}, which estimates the relative camera pose $\mathcal{P}_{t}^{t+1}$ via linear regression, directly recovering translation and rotation while bypassing the need for auxiliary sensors to estimate scale.}
    \label{fig:overview}
\end{figure*}%
\section{Methodology}\label{section:methodology}
We address monocular VO for UAVs in forest environments. Given two consecutive RGB frames $I^t$ and $I^{t+1}$, MonoS6VO estimates the 6-DoF relative camera motion $\mathcal{P}_t^{t+1} = (\mathbf{R}, \mathbf{T})$, with $\mathbf{R} \in SO(3)$ the relative rotation and $\mathbf{T} \in \mathbb{R}^3$ the metric relative translation. Our pipeline mirrors the two-stage structure of classical VO, which matches local features across frames and recovers
motion from the correspondences, but replaces the geometric solver with a learned decoder that regresses metric motion directly. It thus comprises two components, the \textit{Feature Matching} module and the \textit{Fourier Pose
Decoder}, as shown in Figure~\ref{fig:overview}.

\subsection{Feature Matching}
\label{section:selectiveglue}
The first stage establishes sparse correspondences between consecutive frames. A keypoint extractor computes local features independently in each image, and a learned matcher associates them by reasoning jointly over both sets.  We use
SuperPoint~\cite{superpoint2018CVPR} as the extractor, as its sparse keypoints and compact descriptors suit low-latency applications while remaining discriminative. For each frame it produces:
\begin{subequations}\label{eq:entire}
\begin{align}
  F^t &= (\mathbf{d}^t_i,\mathbf{p}^t_i)\label{eq:area},\quad \forall i \in \{1, \cdots, M\} \\
  F^{t+1} &= (\mathbf{d}^{t+1}_j,\mathbf{p}^{t+1}_j)\label{eq:circ},\quad \forall j \in \{1, \cdots, N\}
\end{align}
\end{subequations}
where $\mathbf{d} \in \mathbb{R}^{D}$, $D=256$, are visual descriptors and $\mathbf{p}=(u,v)$ are pixel coordinates. 

\begin{figure}[bht]
    \centering
    \includegraphics[width=0.95\linewidth]{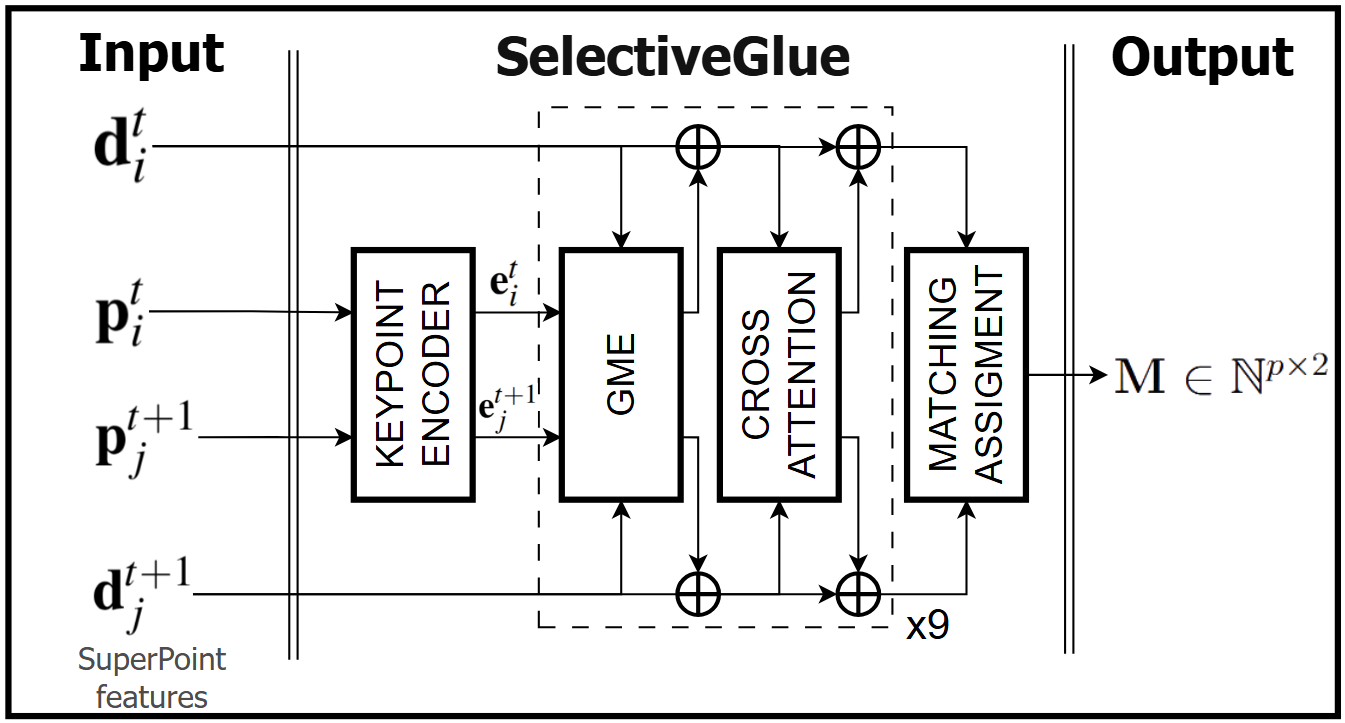}
    \caption{Proposed matcher, SelectiveGlue. SuperPoint extracts the features $F^{t}$ and $F^{t+1}$. SelectiveGlue aggregates intra-image context with linear time and memory cost using the GME module via RoPE and Selective State Space~(S6). Then, a \textit{Cross-attention} block aggregates inter-image context. Finally, the \textit{Matching Assignment} module computes the correspondence probabilities by combining similarity and matchability scores with \textit{dual-softmax} to generate the correspondence vector \text{$\mathbf{M} \in \mathbb{N}^{p\times2}$.}}
    \label{fig:feature_matching}
\end{figure}

We propose SelectiveGlue (see Figure~\ref{fig:feature_matching}), a matcher that replaces intra-image self-attention with a selective state-space model~\cite{mamba2024COLM} whose cost is linear in the number of keypoints.

For frame $I^t$, SelectiveGlue normalizes each $\mathbf{p}^t_i$ to $[-1,1]$ and maps it to a positional encoding via Learnable Fourier Features~\cite{learnablefourier2021neuroips}, with angles $\theta^t_{i,k} = \mathbf{w}_k^{\top}\mathbf{p}^t_i$ for learnable frequencies $\mathbf{w}_k \in \mathbb{R}^2$, $k = 1,\dots,D/2$. Each angle is replicated over consecutive channel pairs so that the encoding can later be applied to the descriptor as a rotation, forming $\mathbf{e}_i^t \in \mathbb{R}^{2 \times D}$:
\begin{equation}
  \mathbf{e}_i^t =
  \begin{bmatrix}
    \cos\theta_{i,1}^t & \cos\theta_{i,1}^t & \cdots & \cos\theta_{i,D/2}^t & \cos\theta_{i,D/2}^t \\
    \sin\theta_{i,1}^t & \sin\theta_{i,1}^t & \cdots & \sin\theta_{i,D/2}^t & \sin\theta_{i,D/2}^t
  \end{bmatrix},
\end{equation}
whose rows $\mathbf{e}_{i,1}^t$ and $\mathbf{e}_{i,2}^t$ hold the cosine and sine terms, respectively.

Next, the Geometric-aware Mamba Encoder (GME) maps $(\mathbf{d}^t_i, \mathbf{e}^t_i) \mapsto \mathbf{g}^t_i$, producing a descriptor that is anchored to its image position and carries the context of all other keypoints in the same image. The descriptor is linearly expanded and split into two complementary vectors,
\begin{equation}
    [\mathbf{x}^t_i \, ; \, \mathbf{z}^t_i] = \text{Linear}(\mathbf{d}^t_i), \quad \mathbf{x}^t_i, \mathbf{z}^t_i \in \mathbb{R}^{D} \quad.
    \label{eq:gme_split}
\end{equation}

Inspired by Mamba-3~\cite{mamba32026ICLR} concepts, we fuse position into $\mathbf{x}^t_i$ using RoPE~\cite{roformer2024neuro}:
\begin{equation}
    \hat{\mathbf{x}}_i^t = \mathbf{x}_i^t \odot \mathbf{e}_{i,1}^t + \mathrm{rot}(\mathbf{x}_i^t) \odot \mathbf{e}_{i,2}^t   
\end{equation}
where $\odot$ denotes the Hadamard product and the $\mathrm{rot}(\cdot)$ operator inverts the order and sign of consecutive pairs in $\mathbf{x}_i^t$. The geometrically anchored vector $\hat{\mathbf{x}}_i$ passes through an activation function $\sigma$~(SiLU~\cite{elfwing2018silu}) and enters the Selective State Space~(S6) block~\cite{mamba2024COLM}. The recurrent equation that models the S6 block is described as follows:
\begin{subequations}\label{eq:gme_s6}
\begin{align}
    \mathbf{h}_k &= \bar{\mathbf{A}}_k h_{k-1} + \bar{\mathbf{B}}_k \hat{\mathbf{x}}^t_{k} \\
    \mathbf{y}_k &= \bar{\mathbf{C}}_k \mathbf{h}_k \quad,
\end{align}
\end{subequations}
where $\bar{\mathbf{A}}_k$, $\bar{\mathbf{B}}_k$, and $\bar{\mathbf{C}}_k$ are the learnable parameters, with $\mathbf{B}_k$, $\mathbf{C}_k$, and $\Delta_k$ being input-dependent~($\hat{\mathbf{x}}^t_{k}$), discretized via \textit{Zero-order Hold}~(ZOH, details in \cite{mamba2024COLM}). Since the S6 module operates sequentially, the vector $\hat{\mathbf{x}}^t_k$ represents the same descriptor $\hat{\mathbf{x}}^t_i$, but reindexed by the time step $k \in \{1, \dots, M\}$ of the recurrent equation~\ref{eq:gme_s6}. The vector with local information $\mathbf{z}^t_i$ is unified with the geometry- and context-enriched output $\mathbf{y}^t_i$ by the Hadamard product:
\begin{equation}
    \mathbf{g}_i = \mathbf{y}^t_i \odot \sigma(\mathbf{z}^t_i).
    \label{eq:gme_gate}
\end{equation}
Finally, the original visual descriptor $\mathbf{d}^t_i$ is updated with global context as follows:
\begin{equation}
    \mathbf{d}_{i}^{t,(l+1)} = \mathbf{d}_{i}^{t,(l)} + \text{MLP}\left( \left[ \mathbf{d}_{i}^{t,(l)} \parallel \mathbf{g}_{i}^{t,(l)} \right] \right),
\end{equation}
where $[\cdot \parallel \cdot]$ denotes concatenation and the GELU-activated
MLP ~\cite{gelu2017ICLR} projects back to dimension $D$.

The inter-image context aggregation $\Omega^t_i$ uses a symmetric bidirectional cross-attention mechanism~\cite{bicrossattn2024NEUROIPS},  where, as in LightGlue~\cite{lightglue2023ICCV}, the similarity score between points from different images can be symmetrically expressed by the inner product:

\begin{equation}
    a_{ij}^{IS} = (\mathbf{k}_i^I)^\top \mathbf{k}_j^S = a_{ji}^{SI}.
\end{equation}
where $I$ is the reference image $I^t$ and $S$ is the opposite image $I^{t+1}$, such that $S = \{I^t, I^{t+1}\} \setminus I$. The context is the weighted average of the opposite image descriptor projections:
\begin{equation}
    \Omega^t_{i} = \sum_{j \in S} \alpha_{ij}^{IS} \mathbf{W}_v \mathbf{d}_j^S,
\end{equation}
where $\mathbf{W}_v$ is the linear projection matrix for values, and $\alpha_{ij}^{IS}$ is $\text{softmax}_j(a_{ij}^{IS})$ The update $\mathbf{d}^t_i$ is computed similarly to the GME.

The assignment module combines a similarity matrix~\cite{superglue2020cvpr} and per-keypoint matchability ~\cite{lightglue2023ICCV} via dual-softmax~\cite{loftr2021cvpr} to predict mutual correspondence probabilities. We first define the similarity $S_{i,j} = \text{Linear}(\mathbf{d}_i^{t})^T \text{Linear}(\mathbf{d}_j^{t+1})$, $\forall(i,j) \in I^t \times I^{t+1}$, and the two directional softmax probabilities:
\begin{equation}
    P_{ij}^{\rightarrow} = \frac{\exp(S_{ij})}{\sum_{k\in t+1}\exp(S_{ik})}, \qquad
    P_{ij}^{\leftarrow} = \frac{\exp(S_{ij})}{\sum_{k\in t}\exp(S_{kj})}
\end{equation}

where $P_{ij}^{\rightarrow}$ normalizes along row $i$ (softmax over candidates in $I^{t+1}$) and $P_{ij}^{\leftarrow}$ normalizes along column $j$ (softmax over candidates in $I^t$). The mutual correspondence probability is then:
\begin{equation}
P_{ij} = \beta_i^t\,\beta_j^{t+1}\, P_{ij}^{\rightarrow}\, P_{ij}^{\leftarrow}
\end{equation}
where $\beta_i^t = \text{Sigmoid}(\text{Linear}(\mathbf{d}_i^t)) \in [0,1]$ and $\beta_j^{t+1} = \text{Sigmoid}(\text{Linear}(\mathbf{d}_j^{t+1})) \in [0,1]$ denote the matchability scores of each keypoint. A validation threshold $\tau$ is used to filter the final set of corresponding pairs into the matrix $\mathbf{M} \in \mathbb{N}^{p\times2}$.

\subsection{Fourier Pose Decoder}
Since 2D--2D correspondences constrain translation only up to scale, the metric magnitude cannot be observed from geometry. Following ForestVO~\cite{pritchard2025forestvo}, we learn it as a prior over scene depth and camera motion from the training distribution. Our \textit{Fourier Pose Decoder} (Fig.~4) takes the SelectiveGlue matches between $t$ and $t+1$, embeds their coordinates and 2D displacements with Learnable Fourier features, refines them via a Transformer, and aggregates inliers through attention pooling to regress 6D rotation, unit translation direction, and metric scale directly.

We define the module's input as $\mathbf{C} \in \mathbb{R}^{p \times 6}$, obtained by indexing the keypoints $\mathbf{p}^t_i=(u_i,v_i)$ and $\mathbf{p}^{t+1}_j=(u_j,v_j)$ through the pairs $(i,j) \in \mathbf{M}$ predicted by the \textit{Feature Matching} module, and concatenating them with the relative displacement of the correspondence, such that each row
\begin{equation}
    \mathbf{c}_k = [\,u_i,\ v_i,\ u_j,\ v_j,\ \Delta u_k,\ \Delta v_k\,] \in \mathbb{R}^6\quad ,
\end{equation}
with $(\Delta u_k, \Delta v_k) = (u_j - u_i,\ v_j - v_i)$, injects a spatial displacement bias without requiring the model to implicitly learn it from the absolute coordinates. Each $\mathbf{c}_k$ is projected into a latent space by an MLP $\mu(\cdot)$, with $\mu(\mathbf{c}_k) \in \mathbb{R}^d$.

\begin{figure}[bth]
    \centering
    \includegraphics[width=0.72\linewidth]{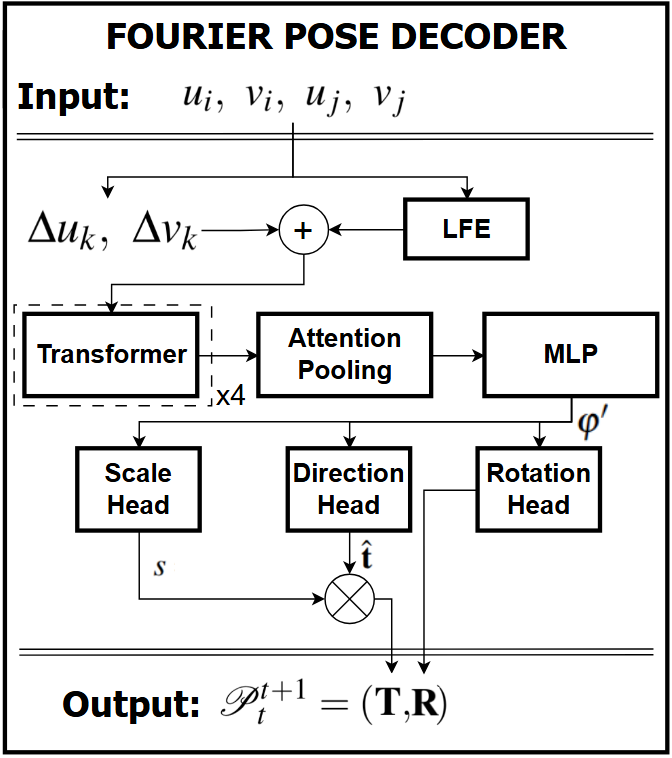}
    \caption{Architecture of the \textit{Fourier Pose Decoder}. The coordinates $(u_i,v_i,u_j,v_j)$ are encoded by the \textit{Learnable Fourier Encoding} (LFE) module and added to the displacement $(\Delta u_k, \Delta v_k)$, feeding a self-attention \textit{Transformer}. The \textit{Attention Pooling} filters outliers and generates $\varphi'$, used by three regression heads to estimate the scale $s$, direction $\hat{\mathbf{t}}$, and rotation $\mathbf{R}$, composing $\mathcal{P}_t^{t+1} = (\mathbf{T}, \mathbf{R})$.}
    \label{fig:placeholder}
\end{figure}

Since $\mathbf{C}$ is invariant to the permutation of its rows, a sequential positional encoding—such as the one from ForestVO's \textit{Pose Transformer}~\cite{pritchard2025forestvo}—would impose an arbitrary order on the data. Instead, we propose a Learnable Fourier Encoding~(LFE) over the absolute coordinates $\mathbf{q}_k = (u_i, v_i, u_j, v_j) \in \mathbb{R}^4$,
\begin{equation}
    \gamma(\mathbf{q}_k) = \big[\, \sin(2\pi\,\mathbf{q}_k \mathbf{W}),\ \cos(2\pi\,\mathbf{q}_k \mathbf{W}) \,\big]\quad ,
\end{equation}
where $\mathbf{W} \in \mathbb{R}^{4 \times d/2}$ is a trainable frequency matrix, $\mathbf{W} \sim \mathcal{N}(0, \varsigma^2)$, whose learnable nature allows the model to adjust the spatial resolution of the encoding from the training data, rather than fixing it a priori. The final representation of each correspondence combines the token embedding with the positional encoding,
\begin{equation}
    \mathbf{z}_k = \mu(\mathbf{c}_k) + \gamma(\mathbf{q}_k)\quad ,
\end{equation}
which is then contextualized by a \textit{Transformer encoder} with $L=4$ self-attention layers, $\{\mathbf{h}_k\}_{k=1}^{p} = \text{TransformerEncoder}\big(\{\mathbf{z}_k\}_{k=1}^{p}\big)$.

Unlike ForestVO~\cite{pritchard2025forestvo}, which aggregates the representations by simple averaging, we apply an \textit{Attention Pooling} mechanism: an inlier score $w_k$ is assigned to each correspondence through an MLP $\rho(\cdot)$, normalized via softmax,
\begin{equation}
    w_k = \frac{\exp\big(\rho(\mathbf{h}_k)\big)}{\sum_{l=1}^{p} \exp\big(\rho(\mathbf{h}_l)\big)}\quad ,
\end{equation}
functioning simultaneously as an aggregation weight and a soft inlier score, which allows for the active filtering of outliers. The global scene vector is obtained by $\mathbf{\varphi} = \sum_{k=1}^{p} w_k\, \mathbf{h}_k$, refined by an MLP $\tau(\cdot)$ into $\mathbf{\varphi}' = \tau(\mathbf{\varphi}) \in \mathbb{R}^d$.

The relative rotation is directly regressed from $\mathbf{\varphi}'$ in the continuous 6D representation~\cite{zhou2019continuity}, $\mathbf{r} = W_r\, \mathbf{\varphi}' \in \mathbb{R}^6$, converted to $\mathbf{R} \in SO(3)$ via Gram-Schmidt orthonormalization.

For the translation, instead of regressing the vector $\mathbf{t} \in \mathbb{R}^3$ directly as in ForestVO~\cite{pritchard2025forestvo}, we decouple the prediction into a unit direction $\hat{\mathbf{t}}$ and a scalar magnitude $s$, given the scale unobservability inherent to 2D-2D monocular correspondences:
\begin{align}
    \hat{\mathbf{t}} &= \frac{W_d\, \mathbf{\varphi}'}{\lVert W_d\, \mathbf{\varphi}' \rVert} \quad , &
    s &= \exp\big(W_s\, \mathbf{\varphi}'\big) \quad ,
\end{align}
with the final translation given by $\mathbf{T} = s\,\hat{\mathbf{t}}$. This factorization mathematically resolves the scale ambiguity, since the network optimizes direction and magnitude independently, rather than regressing a composite and ill-conditioned quantity directly from the 2D-2D correspondences.

\subsection{Supervised Training}
The system is trained in two stages: SelectiveGlue first, then the Fourier Pose Decoder on its output. The workstation used for the experiments is equipped with Ryzen 9 7900, 64~GB of RAM, and RTX 4070 Ti Super with 16~GB of VRAM.

\subsubsection{SelectiveGlue}

Following~\cite{superglue2020cvpr,lightglue2023ICCV}, we pre-train on synthetic homographies and fine-tune on real scenes, both in Glue-Factory~\cite{gluestick2023ICCV,lightglue2023ICCV}. Pre-training uses Revisiting Oxford and Paris~\cite{radenovic2018revisiting} (40k/3k train/val images) for 40 epochs with batch size 32, learning rate $10^{-4}$, and $10\times$ exponential decay from epoch 20; 512 SuperPoint features are extracted per image and pairs with reprojection error above 3~px are labelled incorrect. Fine-tuning uses MegaDepth~\cite{megadepth2018CVPR}, whose SfM and multi-view-stereo depth provides ground-truth correspondences, for 40 epochs with batch size 16, learning rate $10^{-5}$, and the same decay schedule; because the depth maps are incomplete and contain occlusions, matches with Sampson error above $5~px$ are treated as outliers.

In both stages the assignment $\mathbf{P}$ is supervised by the ground-truth correspondences $M$ between the two views, $A$ and $B$. As in LightGlue, we minimize the negative log-likelihood of the assignment at every layer $\ell$,

\begin{equation}
\begin{aligned}
\text{loss} = -\frac{1}{L} \sum_{\ell} \Bigg(
& \frac{1}{|M|} \sum_{(i,j) \in M} \log {}^{\ell}\mathbf{P}_{ij} \\
+ & \frac{1}{2|\bar{A}|} \sum_{i \in \bar{A}} \log\left(1 - {}^{\ell}\beta_i^A\right) \\
+ & \frac{1}{2|\bar{B}|} \sum_{j \in \bar{B}} \log\left(1 - {}^{\ell}\beta_j^B\right)
\Bigg).
\end{aligned}
\label{eq:loss}
\end{equation}
where $\bar{A}$ and $\bar{B}$ are the keypoints of each image labelled unmatched and ${}^{\ell}\beta$ is the matchability predicted at layer $\ell$.

\subsubsection{Fourier Pose Decoder}
The Fourier Pose Decoder is trained end-to-end on the set of correspondences extracted by the feature matching module, using the Adam optimizer with a learning rate of $1\times10^{-3}$ and a weight decay of $1\times10^{-5}$, for 10 epochs and a batch size of 16. We train on synthetic scene sequences from TartanAir: Gascola, Season Forest, and Season Forest Winter, split into 75k and 13k images for training and validation, respectively.

The loss function combines five terms. The rotation loss $\mathcal{L}_{\text{r}}$ is supervised by the geodesic distance in $SO(3)$ between the predicted matrix $\mathbf{R}$ and the ground truth matrix $\mathbf{R}^{*}$ provided by TartanAir~\cite{tartanair2020iros}, thereby avoiding direct penalization of the 6D representation. The translation loss $\mathcal{L}_{\text{t}}$ is supervised separately in direction, via cosine similarity, and in magnitude, via L1 error in a logarithmic scale.

Additionally, we incorporate two auxiliary terms that anchor the prediction directly to the geometric observations. The first, $\mathcal{L}_{\text{e}}$, is an epipolar loss weighted by the \textit{inlier} scores $w_k$ from the Attention Pooling, defined over the Sampson distance $d_k$ between each correspondence $k$ and the essential matrix derived from the predicted pose:
\begin{equation}
    \mathcal{L}_{\text{e}} = \frac{\sum_{k=1}^{p} w_k\,\log\!\big(1 + d_k/\epsilon\big)}{\sum_{k=1}^{p} w_k}\quad .
\end{equation}
The second term, $\mathcal{L}_{\text{in}}$, is a binary cross-entropy loss that directly supervises the scores $w_k$ using \textit{inlier}/\textit{outlier} labels. We obtain these labels by applying a threshold to the same Sampson distance, computed here between the correspondences and the ground-truth pose.

The two main terms, $\mathcal{L}_r$ and $\mathcal{L}_t$, are combined using homoscedastic uncertainty weighting~\cite{kendall2018multi}, removing the need for manual tuning between rotation and translation. The two auxiliary geometric terms, $\mathcal{L}_e$ and $\mathcal{L}_{in}$, are added with fixed weights (0.1 and 0.5, respectively), determined empirically:
\begin{equation}\mathcal{L}_{\text{total}} = e^{-\kappa_{\text{r}}}\mathcal{L}_{\text{r}} + \kappa_{\text{r}} + e^{-\kappa_{\text{t}}}\mathcal{L}_{\text{t}} + \kappa_{\text{t}} + 0.1\,\mathcal{L}_{\text{e}} + 0.5\,\mathcal{L}_{\text{in}}\text{ } ,\label{eq:loss_decoder}\end{equation}where $\kappa_{\text{r}}$ and $\kappa_{\text{t}}$ are learnable scalar log-variance parameters, optimized jointly with the rest of the model parameters.

%% file: sections/04_experiments.tex
\section{Experiments}\label{section:experiments}
We evaluate our method on relative pose estimation tasks using two datasets, one synthetic and one real-world, to measure frame-to-frame matching quality. We then evaluated the full system (MonoS6VO) on synthetic forest trajectories from the TartanAir dataset and real-world flights conducted by us to report UAV tracking metrics. For all experiments, we utilized the left camera sensor frames from the datasets to simulate a monocular camera setup.

\subsection{Relative pose estimation}
SelectiveGlue was evaluated on the synthetic scene sequences from TartanAir: Gascola Easy P008, Gascola Hard P009, Seasons Forest Easy P011, Seasons Forest Hard P006, Seasons Forest Winter Easy P009, and Seasons Forest Winter Hard P018. Additionally, we used the real-world scenes S01\_13Hz, S02\_13Hz, and W01\_13Hz from the FinnForest dataset~\cite{finnforest2020ras}.

We report the Area Under the Curve (AUC) of the cumulative error using LO-RANSAC with LM-refinement~\cite{PoseLib}, decomposed into rotation and translation. We compute pose error as the maximum angular error between rotation and translation and report its AUC at thresholds of $5^o$, $10^o$, and $20^o$.

We compared our SelectiveGlue against the following matching methods: Nearest-Neighbor (NN), SuperGlue~\cite{superglue2020cvpr}, LightGlue~\cite{lightglue2023ICCV}, and ForestGlue~\cite{pritchard2025forestvo}. Table~\ref{tab:aucs} presents the results using 2048 SuperPoint features. 

Our method outperformed all compared methods in terms of AUC metrics on both TartanAir and FinnForest across all three thresholds (5°, 10°, 20°). Compared to ForestGlue on TartanAir, it achieved significant gains at the 5° AUC threshold, scoring 0.7567 against 0.7147. In addition to higher pose quality, it showed superior computational performance, reaching nearly twice the FPS of ForestGlue (30 vs. 17) and LightGlue (30 vs. 20), trailing only NN (45 FPS), the simplest and least accurate method. The results on FinnForest were similar across all methods. This is due to the nature of the frames in this dataset, which has a high frame rate and generates less challenging image pairs with significant overlap. Even so, our SelectiveGlue managed to achieve better results than the other methods across all metrics.
\begin{table}[htb]
    \centering
    \footnotesize
    \caption{AUC metrics in TartanAir and FinnForest scenes for different state-of-the-art feature matching methods using 2048 SuperPoint features. The best, second-best, and third-best results are highlighted in \textbf{bold} (1st), \underline{underlined} (2nd), and \textit{italic} (3rd).}
    \label{tab:aucs}
    \setlength\tabcolsep{4pt} 
    \resizebox{\columnwidth}{!}{
    \begin{tabular}{@{} l c c c @{}} 
    \toprule
    \multirow{3}{*}{Method} & TartanAir & FinnForest & \multirow{3}{*}{Runtime~(FPS)~$\uparrow$} \\
    \cmidrule(lr){2-2} \cmidrule(lr){3-3}
    & LO-RANSAC AUC & LO-RANSAC AUC & \\
    & 5$^\circ$ / 10$^\circ$ / 20$^\circ$ & 5$^\circ$ / 10$^\circ$ / 20$^\circ$ & \\
    \midrule
    
    NN & 0.7008 / 0.7948 / 0.8549 & \underline{0.3698} / \textit{0.6553} / 0.8100 & \textbf{45} \\
    \addlinespace
    
    SuperGlue & \underline{0.7182} / 0.8088 / 0.8654 & \underline{0.3698} / 0.6552 / 0.8098 & 16 \\
    \addlinespace
    
    LightGlue & 0.7162 / \textit{0.8093} / \underline{0.8703} & 0.3696 / 0.6551 / 0.8098 & 20 \\
    \addlinespace
    
    ForestGlue & 0.7147 / 0.8068 / 0.8627 & 0.3696 / 0.6552 / \textit{0.8101} & 17 \\
    \addlinespace   
    
    \textbf{SelectiveGlue~(Our)} & \textbf{0.7567} / \textbf{0.8362} / \textbf{0.8833} & \textbf{0.3710} / \textbf{0.6584} / \textbf{0.8147} & \underline{30} \\
    
    \bottomrule
    \end{tabular}
    }
\end{table}
\subsection{Tracking in synthetic scenes}
We evaluated MonoS6VO~(SelectiveGlue + Fourier Pose Decoder) on its ability to estimate UAV displacement in the same synthetic TartanAir scenes reported in Table~\ref{tab:aucs}. Following the experimental setup of ForestVO~\cite{pritchard2025forestvo}, we report the Relative Pose Error (RPE) for translation and rotation, KITTI scores, which measure translational and rotational drift (\%) and (°/m), respectively, averaged over subsequences of varying length, and the Absolute Trajectory Error (ATE) to measure the global consistency of the estimated trajectories.

We compare our method against other visual odometry approaches that rely purely on optical sensors in a monocular setup. Specifically, MonoS6VO is compared to the learning-based baselines DeepV2D~\cite{DeepV2D2020ICLR}, TartanVO~\cite{wang2021tartanvo}, and ForestVO~\cite{pritchard2025forestvo}. Both MonoS6VO and ForestVO utilize 2048 SuperPoint features. Table~\ref{tab:vo_sintetic} reports the mean and standard deviation of the odometry metrics.
\begin{table}[htbp]
\centering
\caption{Mean and Standard Deviation of Visual Odometry metrics for the evaluated methods on TartanAir synthetic scenes. The best result is highlighted in \textbf{bold} and the second best is \underline{underlined}.}
\label{tab:vo_sintetic}
\resizebox{\columnwidth}{!}{
\begin{tabular}{l ccccc}
\toprule
\multirow{2}{*}{\textbf{Method}} & \multicolumn{2}{c}{\textbf{RPE}~$\downarrow$} & \multicolumn{2}{c}{\textbf{KITTI}~$\downarrow$} & \textbf{ATE}~$\downarrow$ \\
\cmidrule(lr){2-3} \cmidrule(lr){4-5} \cmidrule(lr){6-6}
 & $\Delta t$ (m) & $\Delta r$ ($^\circ$) & $\Delta t$ (\%) & $\Delta r$ ($^\circ$/m) & (m) \\
\midrule
DeepV2D & 26.08 $\pm$ 12.42 & 1.50 $\pm$ 0.48 & 0.87 $\pm$ 0.08 & 4.35 $\pm$ 0.82 & 16.70 $\pm$ 7.70 \\
\addlinespace
TartanVO & 71.29 $\pm$ 44.02 & \textbf{0.11 $\pm$ 0.07} & 2.20 $\pm$ 0.53 & \textbf{0.21 $\pm$ 0.05} & 60.11 $\pm$ 37.05 \\
\addlinespace
ForestVO & \underline{20.04 $\pm$ 14.04} & 1.12 $\pm$ 0.43 & \underline{0.39 $\pm$ 0.10} & 2.35 $\pm$ 0.67 & \underline{11.86 $\pm$ 8.15} \\
\addlinespace
\textbf{MonoS6VO~(Our)} & \textbf{10.89 $\pm$ 6.80} & \underline{0.45 $\pm$ 0.21} & \textbf{0.25 $\pm$ 0.06} & \underline{1.00 $\pm$ 0.37} & \textbf{7.32 $\pm$ 4.40} \\
\bottomrule
\end{tabular}
}
\end{table}

MonoS6VO outperformed ForestVO across most odometry metrics on the synthetic TartanAir scenes. It reduced the translational RPE from 20.04~m to 10.89~m and the rotational RPE from $1.12^o$ to $0.45^o$. For KITTI scores, translational drift dropped from 0.39\% to 0.25\%, while rotational drift decreased from $2.35^o$/m to $1.00^o$/m. The ATE was reduced from 11.86~m to 7.32~m, indicating globally more consistent trajectories. TartanVO attains lower rotational RPE ($0.11^\circ$ vs.\ $0.45^\circ$) via dense optical flow and up-to-scale training, whereas MonoS6VO achieves far better translation and ATE ($7.32$\,m vs.\ $60.11$\,m) without external scale alignment. Our method directly estimates the metric scale of the trajectory without relying on IMU, LiDAR, or stereo cameras, unlike approaches that frequently require additional sensors to resolve the scale ambiguity inherent in monocular odometry.

\subsection{Real flight in forest environment}
We conducted real-world flights in a forest environment using a Holybro x500v2 UAV equipped with an F9P M10 GPS and a pre-calibrated Zed camera. Five different flights were performed, and subsequently, in an offline step, the GPS data was processed to generate the poses following the structure of the TartanAir datasets~\cite{tartanair2020iros}. Flights were conducted under clear skies with stable GPS reception and no nearby obstructions to generate pseudo-ground-truth, however, nominal standalone GNSS accuracy ($\sim$1--3\,m) sets an uncertainty floor on the reported ATE. Four flights and some samples from the FinnForest dataset, totaling 7k images, were used for domain adaptation of the Fourier Pose Decoder to real-world scenes. The decoder was trained for an additional 15 epochs with a learning rate of $10^{-5}$. The performance of MonoS6VO was compared with the Zed camera SDK VO and with ForestVO, which was adapted to real scenes following the same procedure as our method. The results are presented in Table~\ref{tab:vo_real_forest} and correspond to the flight trajectory in Figure~\ref{fig:teaser_a}.

\begin{table}[htbp]
\centering
\caption{Visual Odometry metrics for the evaluated methods on real-world forest environment flights. The best result is highlighted in \textbf{bold} and the second best is \underline{underlined}. For the Zed VO we just used the left image to simulate monocular camera.}
\label{tab:vo_real_forest}
\resizebox{\columnwidth}{!}{
\begin{tabular}{l ccccc}
\toprule
\multirow{2}{*}{\textbf{Method}} & \multicolumn{2}{c}{\textbf{RPE}~$\downarrow$} & \multicolumn{2}{c}{\textbf{KITTI}~$\downarrow$} & \textbf{ATE}~$\downarrow$ \\
\cmidrule(lr){2-3} \cmidrule(lr){4-5} \cmidrule(lr){6-6}
 & $\Delta t$ (m) & $\Delta r$ ($^\circ$) & $\Delta t$ (\%) & $\Delta r$ ($^\circ$/m) & (m) \\
\midrule
ZED-SDK-VO & \underline{5.22} & \textbf{0.19} & \textbf{0.20} & \textbf{0.56} & \underline{4.51} \\
ForestVO & 17.28 & 1.61 & 0.55 & 4.63 & 16.21 \\
\textbf{MonoS6VO~(Our)} & \textbf{3.82} & \underline{0.26} & \underline{0.23} & \underline{0.88} & \textbf{2.59} \\
\bottomrule
\end{tabular}
}
\end{table}

MonoS6VO maintains competitive performance with the commercial ZED-SDK-VO solution, achieving a lower absolute trajectory error~(ATE) even when trained with a small set of images. Compared to the ForestVO baseline, we achieved superior results across all metrics.

\subsection{Ablation study}
We validated our design decisions through an ablation study on the Season Forest Hard P006 scene, comparing different MonoS6VO configurations against ForestVO, which is the baseline with a pipeline closest to our method. i) The first configuration consisted of replacing SelectiveGlue with ForestGlue (ForestVO Matcher); ii) the second maintained SelectiveGlue but integrated the Pose Transformer (ForestVO Decoder) instead of the Fourier Pose Decoder; iii) finally, we investigated the use of SelectiveGlue with the DeepVO pose estimator. Table~\ref {tab:ablation_monos6vo} reports results for FPS, odometry metrics, and feature-matching efficiency.
\begin{table}[h]
\centering
\caption{Ablation study for different MonoS6VO configurations evaluated on the Seasons Forest Hard P006 scene.}
\label{tab:ablation_monos6vo}
\renewcommand{\arraystretch}{1.2} 
\resizebox{\linewidth}{!}{
\begin{tabular}{l c ccc cc} 
\toprule
\multirow{3}{*}{Variations} & \multirow{3}{*}{FPS~$\uparrow$} & \multicolumn{3}{c}{Visual Odometry Metrics} & \multicolumn{2}{c}{Matching} \\
\cmidrule(lr){3-5} \cmidrule(lr){6-7}
& & RPE~$\downarrow$ & KITTI~$\downarrow$ & ATE~$\downarrow$ & \multirow{2}{*}{VRAM (GB)~$\downarrow$} & \multirow{2}{*}{GFLOPs~$\downarrow$} \\
& & $\Delta t$(m)/$\Delta r$($^\circ$) & $\Delta t$(\%)/$\Delta r$($^\circ$/m) & (m) & & \\ \midrule
ForestVO & 18.78 & 6.17 / 0.68 & 0.33 / 2.16 & 3.75 & 0.340 & \underline{333.99} \\ 
\textbf{MonoS6VO~(Our)} & \underline{25.89} & \textbf{3.73} / \textbf{0.18} & \textbf{0.22} / \textbf{0.62} & \textbf{2.97} & \underline{0.217} & \textbf{248.23} \\ \hdashline 
\rule{0pt}{3.2ex}         
\text{ }i) ForestGlue & 15.46 & \underline{5.64} / \underline{0.33} & \underline{0.29} / \underline{1.24} & 4.40 & 0.355 & \underline{333.99} \\       
\text{ }ii) ForestVO Decoder & \textbf{27.52} & 5.65 / 0.77 & 0.34 / 2.45 & \underline{3.28} & \textbf{0.203} & \textbf{248.23} \\        
\text{ }iii) DeepVO Decoder & 23.51 & 9.73 / 1.42 & 0.62 / 4.77 & 7.21 & \underline{0.217} & \textbf{248.23} \\
\bottomrule
\end{tabular}%
} 
\end{table}

The ablation study demonstrates that each component of MonoS6VO contributes to the overall performance, outperforming ForestVO across almost all metrics. The full configuration achieved the lowest RPE, KITTI scores, and ATE, along with lower VRAM consumption and fewer GFLOPs, reaching a frame rate nearly 38\% higher than ForestVO (25.89 vs. 18.78 FPS). Replacing SelectiveGlue with ForestGlue worsened accuracy and reduced the frame rate to 15.46 FPS. Swapping the Fourier Pose Decoder for the ForestVO Decoder increased FPS but significantly degraded odometry performance. Note that MonoS6VO, ForestVO Decoder, and DeepVO Decoder share identical GFLOPs (248.23), since these three configurations differ only in the pose decoder while using the same SelectiveGlue matcher. The matching stage dominates the reported computational cost, so changes restricted to the decoder do not alter it. The DeepVO decoder yielded the worst overall performance, validating the design choices made for MonoS6VO.

%% file: sections/05_conclusion.tex
\section{Conclusion}
\label{section:conclusion}

Monocular VO in forests has been limited by two costs: matching robustly
against repetitive texture requires many keypoints, which attention-based
matchers cannot afford onboard, and monocular geometry leaves the metric scale
unobservable. MonoS6VO shows that neither cost is fundamental. Replacing
intra-image self-attention with a selective state-space model preserves the
accuracy that made learned matchers attractive while removing the quadratic
term that made them impractical on UAV hardware, and treating correspondences
as an unordered set with outlier-aware pooling lets a lightweight decoder
recover metric motion from geometry alone, with no IMU, LiDAR, or stereo
camera. The result is a camera-only estimator that outperforms the previous
forest-specific baseline on both accuracy and efficiency, and that can serve
directly as the visual front end of a larger state-estimation stack.

The metric scale is learned as a prior from the training camera and motion
distribution, so transferring the method to a new platform requires adapting
it. We plan to develop rapid, potentially online, fine-tuning on real-flight
data, and to fuse an IMU, which would both anchor the metric scale and add
robustness during aggressive maneuvers. A further direction is a linear
inter-image stage, extending the efficiency gains of SelectiveGlue to the full
matcher.

%% file: references.bib
@article{pritchard2025forestvo,
  author  = {Pritchard, Thomas and Ijaz, Saifullah and Clark, Ronald and Kocer, Basaran Bahadir},
  title   = {{ForestVO}: Enhancing Visual Odometry in Forest Environments through {ForestGlue}},
  journal = {IEEE Robot. Autom. Lett.},
  volume  = {10},
  number  = {6},
  pages   = {5233--5240},
  year    = {2025},
  doi     = {10.1109/LRA.2025.3557738}
}

@inproceedings{zhou2019continuity,
  author    = {Zhou, Yi and Barnes, Connelly and Lu, Jingwan and Yang, Jimei and Li, Hao},
  title     = {On the Continuity of Rotation Representations in Neural Networks},
  booktitle = {Proc. IEEE/CVF Conf. Comput. Vis. Pattern Recognit. (CVPR)},
  pages     = {5745--5754},
  year      = {2019}
}

@inproceedings{radenovic2018revisiting,
  author    = {Radenovi{\'c}, Filip and Iscen, Ahmet and Tolias, Giorgos and Avrithis, Yannis and Chum, Ond{\v{r}}ej},
  title     = {Revisiting {Oxford} and {Paris}: Large-Scale Image Retrieval Benchmarking},
  booktitle = {Proc. IEEE/CVF Conf. Comput. Vis. Pattern Recognit. (CVPR)},
  pages     = {5706--5715},
  year      = {2018},
  doi       = {10.1109/CVPR.2018.00598}
}

@inproceedings{megadepth2018CVPR,
  author    = {Li, Zhengqi and Snavely, Noah},
  title     = {{MegaDepth}: Learning Single-View Depth Prediction from {Internet} Photos},
  booktitle = {Proc. IEEE/CVF Conf. Comput. Vis. Pattern Recognit. (CVPR)},
  pages     = {2041--2050},
  year      = {2018}
}

@inproceedings{tartanair2020iros,
  author    = {Wang, Wenshan and Zhu, Delong and Wang, Xiangwei and Hu, Yaoyu and Qiu, Yuheng and Wang, Chen and Hu, Yafei and Kapoor, Ashish and Scherer, Sebastian},
  title     = {{TartanAir}: A Dataset to Push the Limits of Visual {SLAM}},
  booktitle = {Proc. IEEE/RSJ Int. Conf. Intell. Robots Syst. (IROS)},
  pages     = {4909--4916},
  year      = {2020},
  doi       = {10.1109/IROS45743.2020.9341801}
}

@inproceedings{kendall2018multi,
  author    = {Kendall, Alex and Gal, Yarin and Cipolla, Roberto},
  title     = {Multi-Task Learning Using Uncertainty to Weigh Losses for Scene Geometry and Semantics},
  booktitle = {Proc. IEEE/CVF Conf. Comput. Vis. Pattern Recognit. (CVPR)},
  pages     = {7482--7491},
  year      = {2018}
}

@online{PoseLib,
  author = {Larsson, Viktor and {contributors}},
  title  = {{PoseLib}: Minimal Solvers for Camera Pose Estimation},
  year   = {2020},
  url    = {https://github.com/vlarsson/PoseLib}
}

@article{finnforest2020ras,
  author  = {Ali, Ihtisham and Durmush, Ahmed and Suominen, Olli and Yli-Hietanen, Jari and Peltonen, Sari and Collin, Jussi and Gotchev, Atanas},
  title   = {{FinnForest} Dataset: A Forest Landscape for Visual {SLAM}},
  journal = {Robot. Auton. Syst.},
  volume  = {132},
  pages   = {103610},
  year    = {2020},
  doi     = {10.1016/j.robot.2020.103610}
}

@inproceedings{wang2017deepvo,
  author    = {Wang, Sen and Clark, Ronald and Wen, Hongkai and Trigoni, Niki},
  title     = {{DeepVO}: Towards End-to-End Visual Odometry with Deep Recurrent Convolutional Neural Networks},
  booktitle = {Proc. IEEE Int. Conf. Robot. Autom. (ICRA)},
  pages     = {2043--2050},
  year      = {2017}
}

@article{liu2022largescale,
  author  = {Liu, Xu and Nardari, Guilherme V. and Cladera, Fernando and Tao, Yuezhan and Zhou, Alex and Donnelly, Thomas and Qu, Chao and Chen, Steven W. and Romero, Roseli A. F. and Taylor, Camillo J. and Kumar, Vijay},
  title   = {Large-Scale Autonomous Flight with Real-Time Semantic {SLAM} under Dense Forest Canopy},
  journal = {IEEE Robot. Autom. Lett.},
  volume  = {7},
  number  = {2},
  pages   = {5512--5519},
  year    = {2022}
}

@article{chen2020sloam,
  author  = {Chen, Steven W. and Nardari, Guilherme V. and Lee, Elijah S. and Qu, Chao and Liu, Xu and Romero, Roseli A. F. and Kumar, Vijay},
  title   = {{SLOAM}: Semantic Lidar Odometry and Mapping for Forest Inventory},
  journal = {IEEE Robot. Autom. Lett.},
  volume  = {5},
  number  = {2},
  pages   = {612--619},
  year    = {2020}
}

@article{torresan2017forestry,
  author  = {Torresan, Chiara and Berton, Andrea and Carotenuto, Federico and Di Gennaro, Salvatore Filippo and Gioli, Beniamino and Matese, Alessandro and Miglietta, Franco and Vagnoli, Carolina and Zaldei, Alessandro and Wallace, Luke},
  title   = {Forestry Applications of {UAVs} in {Europe}: A Review},
  journal = {Int. J. Remote Sens.},
  volume  = {38},
  number  = {8--10},
  pages   = {2427--2447},
  year    = {2017}
}

@article{kaartinen2015gnss,
  author  = {Kaartinen, Harri and Hyypp{\"a}, Juha and Vastaranta, Mikko and Kukko, Antero and Jaakkola, Anttoni and Yu, Xiaowei and Py{\"o}r{\"a}l{\"a}, Jiri and Liang, Xinlian and Liu, Jingbin and Wang, Yungshen and Kaijaluoto, Risto and Melkas, Timo and Holopainen, Markus and Hyypp{\"a}, Hannu},
  title   = {Accuracy of Kinematic Positioning Using Global Satellite Navigation Systems under Forest Canopies},
  journal = {Forests},
  volume  = {6},
  number  = {9},
  pages   = {3218--3236},
  year    = {2015},
  doi     = {10.3390/f6093218}
}

@article{tian2020sar,
  author  = {Tian, Yulun and Liu, Katherine and Ok, Kyel and Tran, Loc and Allen, Danette and Roy, Nicholas and How, Jonathan P.},
  title   = {Search and Rescue under the Forest Canopy Using Multiple {UAVs}},
  journal = {Int. J. Robot. Res.},
  volume  = {39},
  number  = {10--11},
  pages   = {1201--1221},
  year    = {2020}
}

@inproceedings{wang2021tartanvo,
  author    = {Wang, Wenshan and Hu, Yaoyu and Scherer, Sebastian},
  title     = {{TartanVO}: A Generalizable Learning-Based {VO}},
  booktitle = {Proc. Conf. Robot Learn. (CoRL)},
  pages     = {1761--1772},
  year      = {2021}
}

@inproceedings{DeepV2D2020ICLR,
  author    = {Teed, Zachary and Deng, Jia},
  title     = {{DeepV2D}: Video to Depth with Differentiable Structure from Motion},
  booktitle = {Proc. Int. Conf. Learn. Representations (ICLR)},
  year      = {2020},
  url       = {https://openreview.net/forum?id=HJeO7RNKPr}
}

@article{dso2018tpami,
  author  = {Engel, Jakob and Koltun, Vladlen and Cremers, Daniel},
  title   = {Direct Sparse Odometry},
  journal = {IEEE Trans. Pattern Anal. Mach. Intell.},
  volume  = {40},
  number  = {3},
  pages   = {611--625},
  year    = {2018},
  doi     = {10.1109/TPAMI.2017.2658577}
}

@article{orbslam2015ieeeTR,
  author  = {Mur-Artal, Ra{\'u}l and Montiel, J. M. M. and Tard{\'o}s, Juan D.},
  title   = {{ORB-SLAM}: A Versatile and Accurate Monocular {SLAM} System},
  journal = {IEEE Trans. Robot.},
  volume  = {31},
  number  = {5},
  pages   = {1147--1163},
  year    = {2015},
  doi     = {10.1109/TRO.2015.2463671}
}

@inproceedings{mamba2024COLM,
  author    = {Gu, Albert and Dao, Tri},
  title     = {{Mamba}: Linear-Time Sequence Modeling with Selective State Spaces},
  booktitle = {Proc. Conf. Lang. Model. (COLM)},
  year      = {2024},
  url       = {https://openreview.net/forum?id=tEYskw1VY2}
}

@inproceedings{learnablefourier2021neuroips,
  author    = {Li, Yang and Si, Si and Li, Gang and Hsieh, Cho-Jui and Bengio, Samy},
  title     = {Learnable {Fourier} Features for Multi-Dimensional Spatial Positional Encoding},
  booktitle = {Proc. Adv. Neural Inf. Process. Syst. (NeurIPS)},
  volume    = {34},
  pages     = {15816--15829},
  year      = {2021}
}

@inproceedings{gelu2017ICLR,
title={Bridging Nonlinearities and Stochastic Regularizers with Gaussian Error Linear Units},
author={Dan Hendrycks and Kevin Gimpel},
booktitle={International Conference on Learning Representations - ICLR},
year={2017},
url={https://openreview.net/forum?id=Bk0MRI5lg}
}

@article{elfwing2018silu,
  author  = {Elfwing, Stefan and Uchibe, Eiji and Doya, Kenji},
  title   = {Sigmoid-Weighted Linear Units for Neural Network Function Approximation in Reinforcement Learning},
  journal = {Neural Netw.},
  volume  = {107},
  pages   = {3--11},
  year    = {2018}
}

@inproceedings{bicrossattn2024NEUROIPS,
  author    = {Hiller, Markus and Ehinger, Krista A. and Drummond, Tom},
  title     = {Perceiving Longer Sequences with Bi-Directional Cross-Attention Transformers},
  booktitle = {Proc. Adv. Neural Inf. Process. Syst. (NeurIPS)},
  volume    = {37},
  pages     = {94097--94129},
  year      = {2024}
}

@inproceedings{mamba32026ICLR,
  author    = {Lahoti, Aakash and Li, Kevin Y. and Chen, Berlin and Wang, Caitlin and Bick, Aviv and Kolter, J. Zico and Dao, Tri and Gu, Albert},
  title     = {{Mamba-3}: Improved Sequence Modeling Using State Space Principles},
  booktitle = {Proc. Int. Conf. Learn. Representations (ICLR)},
  year      = {2026},
  url       = {https://openreview.net/forum?id=HwCvaJOiCj}
}

@inproceedings{gluestick2023ICCV,
  author    = {Pautrat, R{\'e}mi and Su{\'a}rez, Iago and Yu, Yifan and Pollefeys, Marc and Larsson, Viktor},
  title     = {{GlueStick}: Robust Image Matching by Sticking Points and Lines Together},
  booktitle = {Proc. IEEE/CVF Int. Conf. Comput. Vis. (ICCV)},
  pages     = {9706--9716},
  year      = {2023}
}

@inproceedings{mambaglue2025ICRA,
  author    = {Ryoo, Kihwan and Lim, Hyungtae and Myung, Hyun},
  title     = {{MambaGlue}: Fast and Robust Local Feature Matching with {Mamba}},
  booktitle = {Proc. IEEE Int. Conf. Robot. Autom. (ICRA)},
  pages     = {5758--5765},
  year      = {2025},
  doi       = {10.1109/ICRA55743.2025.11128473}
}

@inproceedings{lightglue2023ICCV,
  author    = {Lindenberger, Philipp and Sarlin, Paul-Edouard and Pollefeys, Marc},
  title     = {{LightGlue}: Local Feature Matching at Light Speed},
  booktitle = {Proc. IEEE/CVF Int. Conf. Comput. Vis. (ICCV)},
  pages     = {17627--17638},
  year      = {2023}
}

@inproceedings{jamma2025CVPR,
  author    = {Lu, Xiaoyong and Du, Songlin},
  title     = {{JamMa}: Ultra-Lightweight Local Feature Matching with Joint {Mamba}},
  booktitle = {Proc. IEEE/CVF Conf. Comput. Vis. Pattern Recognit. (CVPR)},
  pages     = {14934--14943},
  year      = {2025}
}

@inproceedings{superpoint2018CVPR,
  author    = {DeTone, Daniel and Malisiewicz, Tomasz and Rabinovich, Andrew},
  title     = {{SuperPoint}: Self-Supervised Interest Point Detection and Description},
  booktitle = {Proc. IEEE/CVF Conf. Comput. Vis. Pattern Recognit. Workshops (CVPRW)},
  pages     = {224--236},
  year      = {2018}
}

@inproceedings{mambavision2025cvpr,
  author    = {Hatamizadeh, Ali and Kautz, Jan},
  title     = {{MambaVision}: A Hybrid {Mamba-Transformer} Vision Backbone},
  booktitle = {Proc. IEEE/CVF Conf. Comput. Vis. Pattern Recognit. (CVPR)},
  pages     = {25261--25270},
  year      = {2025}
}

@inproceedings{superglue2020cvpr,
  author    = {Sarlin, Paul-Edouard and DeTone, Daniel and Malisiewicz, Tomasz and Rabinovich, Andrew},
  title     = {{SuperGlue}: Learning Feature Matching with Graph Neural Networks},
  booktitle = {Proc. IEEE/CVF Conf. Comput. Vis. Pattern Recognit. (CVPR)},
  pages     = {4938--4947},
  year      = {2020}
}

@inproceedings{loftr2021cvpr,
  author    = {Sun, Jiaming and Shen, Zehong and Wang, Yuang and Bao, Hujun and Zhou, Xiaowei},
  title     = {{LoFTR}: Detector-Free Local Feature Matching with Transformers},
  booktitle = {Proc. IEEE/CVF Conf. Comput. Vis. Pattern Recognit. (CVPR)},
  pages     = {8922--8931},
  year      = {2021}
}

@article{roformer2024neuro,
  author  = {Su, Jianlin and Ahmed, Murtadha and Lu, Yu and Pan, Shengfeng and Bo, Wen and Liu, Yunfeng},
  title   = {{RoFormer}: Enhanced Transformer with Rotary Position Embedding},
  journal = {Neurocomputing},
  volume  = {568},
  pages   = {127063},
  year    = {2024},
  doi     = {10.1016/j.neucom.2023.127063}
}

@inproceedings{nister2004visual,
  author    = {Nist{\'e}r, David and Naroditsky, Oleg and Bergen, James},
  title     = {Visual Odometry},
  booktitle = {Proc. IEEE Comput. Soc. Conf. Comput. Vis. Pattern Recognit. (CVPR)},
  volume    = {1},
  pages     = {652--659},
  year      = {2004}
}

@article{qin2018vinsmono,
  author  = {Qin, Tong and Li, Peiliang and Shen, Shaojie},
  title   = {{VINS-Mono}: A Robust and Versatile Monocular Visual-Inertial State Estimator},
  journal = {IEEE Trans. Robot.},
  volume  = {34},
  number  = {4},
  pages   = {1004--1020},
  year    = {2018}
}
